%% file: paper.tex
\documentclass[letterpaper,twocolumn,10pt]{article}
\usepackage{usenix2019_v3}
\usepackage{graphicx,booktabs,amsmath,amssymb,array,url,pifont,capt-of,mathpartir}
\usepackage{listings}
\definecolor{lstkw}{HTML}{1F4E79}\definecolor{lststr}{HTML}{8C3B12}
\definecolor{lstcom}{HTML}{6B6B6B}\definecolor{lstapi}{HTML}{0F5132}\definecolor{lstbg}{HTML}{F6F7F9}
\lstdefinestyle{py}{language=Python,basicstyle=\ttfamily\footnotesize,columns=fullflexible,keepspaces=true,
  keywordstyle=\color{lstkw}\bfseries,stringstyle=\color{lststr},commentstyle=\color{lstcom}\itshape,
  emph={LLM,SamplingParams,generate,dict,list,len},emphstyle=\color{lstapi}\bfseries,
  showstringspaces=false,upquote=true,backgroundcolor=\color{lstbg},frame=tb,framerule=0.4pt,
  rulecolor=\color{lstcom},xleftmargin=2pt,xrightmargin=2pt,framexleftmargin=2pt,framexrightmargin=2pt,
  aboveskip=2pt,belowskip=2pt,numbers=left,numberstyle=\tiny\color{lstcom},numbersep=4pt}
\lstdefinestyle{sh}{basicstyle=\ttfamily\footnotesize,columns=fullflexible,keepspaces=true,backgroundcolor=\color{lstbg},frame=tb,framerule=0.4pt,rulecolor=\color{lstcom},xleftmargin=2pt,xrightmargin=2pt,framexleftmargin=2pt,framexrightmargin=2pt,aboveskip=2pt,belowskip=2pt,upquote=true}
\lstdefinestyle{json}{style=sh,stringstyle=\color{lststr},morestring=[b]"}
\lstdefinestyle{spec}{style=sh,morekeywords={value,state,stage,reads,out,writes,observe,complete,on,factor,when,require},keywordstyle=\color{lstkw}\bfseries}
\graphicspath{{figures/}}
\newcommand{\od}{OverDrive}
\newcommand{\kw}[1]{\textsf{\bfseries #1}}
\newtheorem{theorem}{Theorem}

\hypersetup{
  pdftitle={OverDrive: Fast and Fresh Serving of Vision-Language Driving Programs on Camera Streams},
  pdfauthor={Jianxin Zhao, Mohammad Khoshkdahan, Jiawen Meng, Lei Wan, Jon Crowcroft, Alexey Vinel}}
\begin{document}
\date{}
\title{\od{}: Fast and Fresh Serving of Vision-Language Driving Programs on Camera Streams}
\author{%
  {\normalfont\href{mailto:rho.ajax@gmail.com}{Jianxin Zhao}\textsuperscript{1}}\qquad {\normalfont\href{mailto:mohammad.khoshkdahan@kit.edu}{Mohammad Khoshkdahan}\textsuperscript{1}}\qquad {\normalfont\href{mailto:jiawen.meng@kit.edu}{Jiawen Meng}\textsuperscript{1}}\\[2pt]
  {\normalfont\href{mailto:lei.wan@xitaso.com}{Lei Wan}\textsuperscript{1}}\qquad {\normalfont\href{mailto:jon.crowcroft@cl.cam.ac.uk}{Jon Crowcroft}\textsuperscript{2}}\qquad {\normalfont\href{mailto:alexey.vinel@kit.edu}{Alexey Vinel}\textsuperscript{1}}\\[5pt]
  \textsuperscript{1}Karlsruhe Institute of Technology\qquad \textsuperscript{2}University of Cambridge}
\maketitle

\begin{abstract}
Vision-language models are becoming the reasoning core of autonomous driving, e.g., in trajectory planning programs.
However, serving these VLM programs efficiently on a vehicle in real time is challenging.
Unlike a traditional batch-oriented model serving scenario, a driving program handles a continuous stream of camera frames, each potentially affecting the vehicle's immediate actions. This adds strict latency requirements and makes frame dropping or batching strategies inadequate.
Though there is already work on optimizing specific VLM models, the heterogeneity of different driving programs means hand-written optimizations for one program are not applicable across all.
Moreover, optimizing the inference latency of VLM involves many interacting techniques and configurations, making it challenging to find good optimizations without careful analysis and search.
Thus we present the \od{} system. It describes each driving program in a common language and derives from it which work every frame must do.
Offline, \od{} uses this structure to search for a faster implementation that stays faithful to the original.
Online, it produces a schedule that keeps the vehicle's trajectory fresh.
\od{} achieves single-frame speedups of 1.5--1.9$\times$ on four driving programs, and 1.20$\times$ over expert optimization on another. 
Compared to a standard autotuner, \od{} finds an optimized program that runs 1.41$\times$ faster.
It also raises the fraction of time the vehicle holds a fresh enough trajectory from at most 3\% to 49--63\%.
\end{abstract}

\section{Introduction}
Vision-language models (VLMs) have become the reasoning core of embodied systems. Trained on internet-scale images and text, they bring knowledge that no task-specific dataset covers, and vision-language-action (VLA) models turn that knowledge into control. Robot policies such as RT-2, OpenVLA map camera images and a language instruction directly to actions~\cite{brohan2023rt2,kim2024openvla}. %
Autonomous driving follows the same path. DriveVLM, DriveLM and Waymo's EMMA plan with large VLMs~\cite{tian2024drivevlm,sima2024drivelm,hwang2025emma}. Reasoning in language helps with the rare situations where hand-built pipelines fail, and it lets the vehicle explain what it does.

\begin{figure*}[t]
\centering
\includegraphics[width=\textwidth]{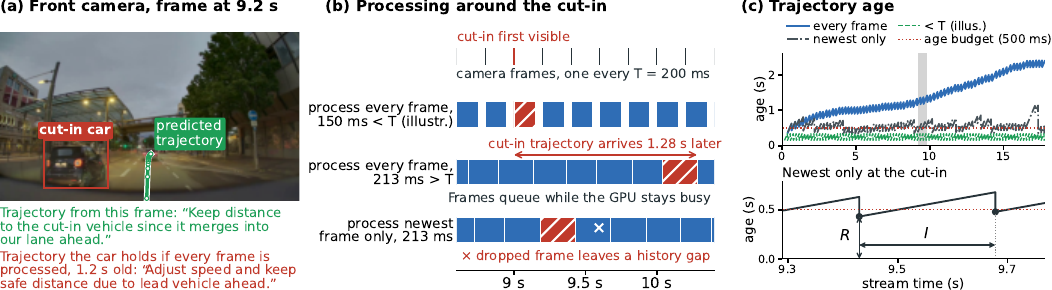}
\caption{Alpamayo on FlashDrive during a cut-in at 5\,Hz. (a) At the cut-in, the current frame yields a new trajectory while the vehicle still follows an older one. (b) Hatched blocks process the cut-in frame. Crosses mark drops. (c) On the newest-only trace, the cut-in trajectory is already $R=430$\,ms old at publication. The next trajectory arrives $I=248$\,ms later.}
\label{fig:stream}
\vspace{-2mm}
\end{figure*}

Trajectory planning is one of the core tasks in autonomous driving which can be based on VLAs. 
On a vehicle, camera frames arrive every few tens to hundreds of milliseconds. The vehicle follows the newest trajectory it holds\footnote{We call what a driving program publishes for a frame its \emph{trajectory}. It may include text produced before the waypoints; where we mean only the waypoints, we say \emph{trajectory points}.} while the model processes later frames. In Fig.~\ref{fig:stream}(a), a car cuts in ahead. When the model processes every frame, the first trajectory that reacts to the cut-in reaches the vehicle 1.28\,s after the frame that showed it. 
Three challenges arise when serving a driving program on a continuous camera stream.

\emph{Challenge 1: heterogeneous programs.} A driving program contains different components: it prepares sensor inputs, encodes images or video, prefills and decodes, runs an action head and carries memory across frames, etc. The bottlenecks differ for each program.
FlashDrive, for example, combines streaming KV reuse, speculative decoding etc. into an expert optimization recipe for Alpamayo~\cite{li2026flashdrive}. Other driving programs expose different opportunities.

\emph{Challenge 2: batching vs. freshness.} 
Traditional serving engines such as vLLM and SGLang~\cite{kwon2023vllm,zheng2024sglang} are designed to maximize throughput by forming large batches, but single-batch serving on a vehicle prioritizes results' freshness and low latency, rather than throughput or GPU utilization.
When a program still cannot finish every frame within the period, serving has two options: queue frames or drop them, as illustrated in Fig.~\ref{fig:stream}(b). At 5\,Hz, the 213\,ms inference time call exceeds the 200\,ms period: queuing delays the cut-in trajectory by 1.28\,s, while dropping frames leaves gaps in its history and can change later trajectories by up to 6.4\,m.

\emph{Challenge 3: large and complex optimization space.} 
There are many possible ways to optimize the inference of a driving program, from quantization and KV reuse to memory management, etc. Each may have multiple parameter settings. Together, they form a large optimization space. Moreover, some optimizations interact with others in non-trivial ways.

To address these challenges, we propose the \od{} system.
It takes a driving program as input, along with its declared dependencies and effects described in a common language.
As output, it searches for an optimized implementation of the program and a suitable online frame schedule that respects the program's fidelity requirements.

We evaluate the effectiveness of \od{} on five open driving programs of very different shapes: SimLingo~\cite{renz2025simlingo} and MindDrive~\cite{fu2026minddrive} drive in closed loop in CARLA; Impromptu~\cite{chi2025impromptu} and Nvidia's Alpamayo~\cite{nvidia2025alpamayo} predict trajectories from camera images; and SafeAuto~\cite{zhang2025safeauto} answers questions about driving videos. 
\od{} achieves single-frame speedups of 1.5--1.9$\times$ on four programs. On Alpamayo, it finds optimizations that yield a 1.20$\times$ speedup over FlashDrive's expert implementation.
When a model is still too slow for its camera frequency, processing every frame leaves the vehicle with a trajectory young enough to act on at most 3\% of the time. \od{} raises this to 49--63\%, keeping average trajectory change within $\sim$2cm. As a comparison, the frame-dropping approach reaches at most 40\% freshness and moves trajectories by a large 12--58\,cm.
The search is also efficient. 
Under the same query cap and fidelity budget, the implementation \od{} finds for SafeAuto is 1.41$\times$ faster per request than the best one found by SMAC, a standard autotuner.

This paper makes three contributions.
\textbf{(1)} A common language for expressing driving programs. It makes structurally different programs analyzable by one set of general rules. From a single description, we can derive which work a program can remove, reuse or skip and which history updates a frame must keep (\S\ref{sec:design}).
\textbf{(2)} The \od{} system, which turns the language into speed and freshness. Offline, its search finds faster implementations in large optimization spaces (\S\ref{sec:search}). Online, its runtime keeps the vehicle's trajectory fresh (\S\ref{sec:execution}).
\textbf{(3)} A comprehensive evaluation of \od{} on five state-of-the-art VLM-based open driving programs from academia and industry.%

\section{Motivation}
\label{sec:background}
\subsection{Heterogeneous programs}
As explained, we study five programs.%
Structurally they share a vision encoder and a language model, but little else. SimLingo optionally writes a description before action queries produce waypoints; MindDrive runs six-camera perception with a temporal memory that later frames read, and then two language experts; Impromptu decodes about 140 tokens that spell six trajectory points; SafeAuto encodes three videos and answers three related questions; Alpamayo prefills a four-camera, four-frame window into a streaming KV cache that later frames read, reasons in text and samples a trajectory with a diffusion action head. 
Where time goes differs just as much: MindDrive spends 145\,ms of 370\,ms on CPU preparation; SafeAuto's prefill and decode dominate; Impromptu is decode-bound; FlashDrive reports a 4.7$\times$ speedup over the original Alpamayo~\cite{li2026flashdrive} mostly by caching. 
These programs have distinct patterns and no universal optimization solution.

\subsection{Freshness matters}
\label{sec:model}

\begin{figure}[t]
\centering
\includegraphics[width=\columnwidth]{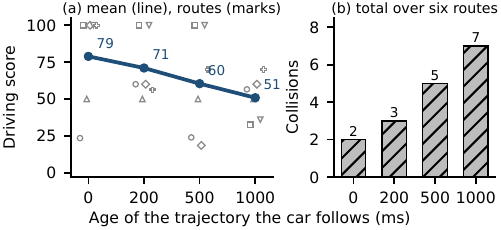}
\caption{MindDrive on six Bench2Drive routes. (a) Driving scores by route (marks) and their mean (line). (b) Collisions.}
\label{fig:stale-plan}
\vspace{-2mm}
\end{figure}

Old trajectories cost driving quality. We ran MindDrive in closed loop on six Bench2Drive routes in CARLA. The model processed every 50\,ms frame in order.%
The controller instead followed the trajectory from earlier than the current frame.
With trajectories age changing from 0 to 500\,ms old, the mean driving score fell from 79 to 60 and total collisions rose from two to five (Fig.~\ref{fig:stale-plan}).

Thus we need to quantify and pay attention to how fresh the vehicle's trajectory is.
Let trajectory $j$ come from a frame taken at $s_j$ and reach the vehicle at $p_j$. It arrives $R_j=p_j-s_j$ old, and the next trajectory follows after $I_j=p_{j+1}-p_j$; the last one is held until the run ends. If the vehicle accepts trajectories up to an age $B$, trajectory $j$ counts until it turns $B$ old or a newer trajectory replaces it. \emph{Age-budget coverage} is the share of a run, of duration $D$ including startup, during which the vehicle holds a trajectory no older than $B$~\cite{yates2021age}:
\begin{equation}
 C_B=\frac{1}{D}\sum_j \min\{I_j,\max(0,B-R_j)\}.
 \label{eq:coverage}
\end{equation}
In Fig.~\ref{fig:stream}(c), the vehicle holds the cut-in trajectory for $I_j=248$\,ms, but it arrives $R_j=430$\,ms old, so only 70\,ms of it counts toward coverage at a 500\,ms age budget.

\begin{figure}[t]
\centering
\includegraphics[trim=0 5bp 0 0,clip,width=\columnwidth]{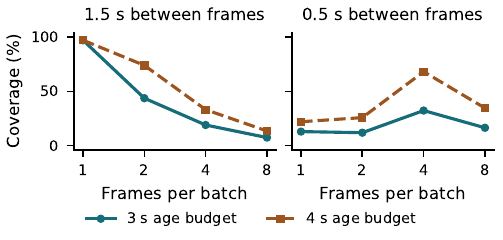}
\caption{Impromptu age-budget coverage as batch size increases. Each point represents one 33-frame stream.} %
\label{fig:batching}
\vspace{-2mm}
\end{figure}

Batching can affect coverage. 
Assuming a batch of two frames, the first frame must wait for the second, while the vehicle keeps driving on its previous trajectory plan.
We use the Impromptu program as an example, which takes about 1.2\,s to process a single frame (Fig.~\ref{fig:batching}).
With 1.5\,s between frames, single-frame processing keeps up, but batching introduces significant delays. Even a 2-frame batch reduces the 3-second-budget coverage from 97.2\% to 43.7\%. 
At one frame every 500\,ms, batching makes sense to drain the growing queue, but a large batch size still hurts age-budget coverage.
Changing the age budget from 3 seconds to 4 seconds improves coverage for batching, but the trend remains.

\subsection{Large optimization space}
\label{sec:space}

\begin{table}[t]
\centering\small
\begin{tabular}{@{}lr@{}}
\toprule
Factor & Settings\\
\midrule
Reuse visual features across questions & on / off\\
Reuse KV across questions & on / off\\
Weight precision & FP16 / NF4 / FP4\\
Final layers kept at full precision & 0--32\\
Precompute quantization scales & on / off\\
Fold RMS weights & on / off\\
Normalization operator & 4 variants\\
Install TileOPs kernels & on / off\\
Decode execution & native / static / graph\\
Valid-length decoding & on / off\\
Weight prefetch & on / off\\
Prefetch mode & serial / overlap\\
\midrule
Base configurations & 304,128\\
Per-layer precision assignments & $3^{32}\approx1.9\times10^{15}$\\
Full declaration & $5.69\times10^{18}$\\
\bottomrule
\end{tabular}
\caption{SafeAuto's optimization factors and the size of its space.}
\label{tab:space}
\vspace{-4mm}
\end{table}

Each program admits many optimizations. An optimization exposes one or more \emph{factors}, such as weight precision or KV reuse; each factor has a few \emph{settings}, such as FP16, NF4 or FP4; and a \emph{configuration} picks one setting for every factor. SafeAuto's twelve factors alone give 304,128 configurations (Table~\ref{tab:space}). Because its precision tools accept any set of layers, each of the 32 layers can also take its own precision, and the space grows to $5.69\times10^{18}$ configurations.

\begin{figure}[t]
\centering
\includegraphics[trim=0 11bp 0 0,clip,width=\columnwidth]{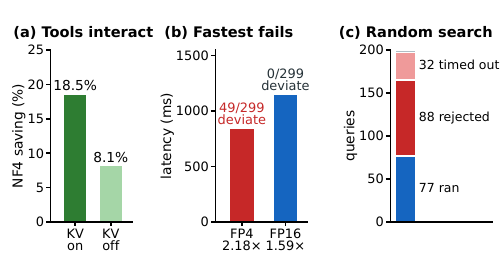}
\caption{SafeAuto's optimization space. (a) NF4 latency savings with and without KV reuse. (b) Latency and deviations on 299 unseen clips. (c) Outcomes of 200 random queries over the full space.}
\label{fig:motivation}
\vspace{-2mm}
\end{figure}

Another problem in search is that factors interact. In Fig.~\ref{fig:motivation}(a), NF4 weights save 18.5\% when KV reuse across questions has already removed most prefill, but only 8.1\% without it.
The reason is that, NF4 speeds up decoding, which reads every weight per token, but slows prefill, which must de-quantize the weights before each matrix multiply.
Quality interacts too (Fig.~\ref{fig:motivation}(b)): the fastest configuration, FP4 with all reuse, passes the development checks and is 2.18$\times$ faster than the original program, but changes answers on 49 of 299 unseen driving clips; FP16 with the same reuse is 1.59$\times$ faster and changes none.

A search that treats the program as a black box learns all this only by running it, and most of those runs are wasted. Of 200 random queries over SafeAuto's space (Fig.~\ref{fig:motivation}(c)), the tools rejected 88 configurations as invalid, 32 timed out and 3 hit infrastructure failures; only 77 produced a measurement.

\section{\od{} Design}
\label{sec:design}

\begin{figure*}[t]
\centering
\includegraphics[width=\textwidth]{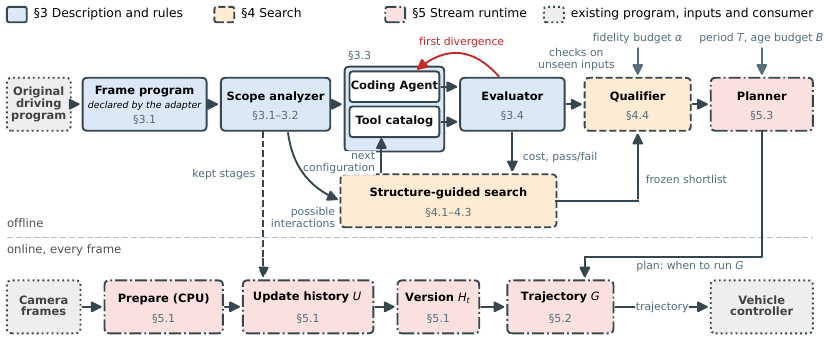}
\caption{\od{} architecture. The qualifier admits implementations offline and the planner chooses a serving plan for the selected $\theta$. The runtime executes that plan on incoming frames.} %
\label{fig:architecture}
\end{figure*}

Given a driving \emph{program} (or the \emph{original}), \od{} chooses both an implementation $\theta$ and a serving plan for the camera stream (Fig.~\ref{fig:architecture}). The user states two requirements: a \emph{fidelity budget} $\alpha$, the largest fraction of inputs on which the implementation's output may differ from the original, and the age budget $B$ of \S\ref{sec:model}. The camera stream supplies the input period $T$. The fidelity budget constrains the choice of $\theta$; the period and the age budget constrain when to publish a new trajectory.

To connect a driving program to \od{}, a developer writes an \emph{adapter} that declares what each stage reads, what it produces and which state it changes (\S\ref{sec:scopes}). 
The \emph{scope analyzer} applies shared rules to these declarations. It reports which work can be removed, computed once or reused, and which history updates later frames need (\S\ref{sec:rules}). The \emph{tool catalog} is a collection of reusable rewrites, such as NF4 weights or KV reuse. These tools and a coding Agent turn the legal rewrites into candidate implementations (\S\ref{sec:candidates}). The \emph{evaluator} runs a candidate on given inputs, times it and compares it with a reference, usually the original (\S\ref{sec:check}). 
This section thus supplies the legal candidates and the evidence about them. \S\ref{sec:search} uses them to search for an optimized implementation, and \S\ref{sec:execution} 
decides on which frames it publishes a trajectory.

\subsection{A language for frame programs}
\label{sec:scopes}

\begin{figure*}[t]
\centering\small
\begin{minipage}[t]{.48\textwidth}
\textbf{(a) Syntax}\par\smallskip\footnotesize
$\begin{array}{@{}r@{\;}c@{\;}l@{}}
P &::=& \mathit{scope}^*\ \mathit{value}^*\ \mathit{state}^*\ \mathit{stage}^*\\ && \quad \kw{observe}\ v^*\ \mathit{factor}^*\ \mathit{constraint}^*\\
\mathit{scope} &::=& \kw{scope}\ \sigma\ \kw{in}\ \sigma'\\
\mathit{value} &::=& \kw{value}\ v\ @\sigma\ [\kw{snapshot}]\\
\mathit{state} &::=& \kw{state}\ h\ @\sigma\ [\kw{alias}\ h']\ [\kw{readers}\ s^*]\ [\kw{reset}]\\
\mathit{stage} &::=& \kw{stage}\ s\ @\sigma\ \kw{reads}\ x^*\ \kw{out}\ v^*\ \kw{writes}\ h^*\\
 && \quad \kw{effects}\ e^*\ [\kw{complete}]\ \kw{on}\ r^*\ \kw{src}\ \ell\\
\mathit{factor} &::=& \kw{factor}\ f \in \{c^+\}\ \kw{on}\ s^*\ \kw{needs}\ d^*\ \kw{contract}\ \kappa\\
\mathit{constraint} &::=& \kw{when}\ f\in C\ \kw{require}\ g\in C'\\[3pt]
x &::=& v \mid h \qquad r ::= \kw{cpu} \mid \kw{gpu} \qquad \kappa ::= \kw{exact} \mid \kw{numeric}\\
\sigma &::=& \textsf{deployment} \sqsupset \textsf{stream} \sqsupset \textsf{frame}\\ && \quad \sqsupset \textsf{request} \sqsupset \textsf{question} \sqsupset \textsf{token}
\end{array}$
\end{minipage}\hfill
\begin{minipage}[t]{.48\textwidth}
\textbf{(b) SafeAuto}\par\smallskip
\ttfamily\footnotesize
\begin{tabular}{@{}l@{}}
state python\_rng @stream readers prepare\\
value weights @deployment\\
value pixels @request snapshot\\
stage prepare @request reads video python\_rng\\
\quad out pixels writes python\_rng complete on cpu\\
stage vision @question reads pixels weights\\
\quad out features complete on gpu\\
stage scales @token reads quant\_metadata\\
\quad out expanded\_scales complete on gpu\\
observe answer\\
factor scales $\in$ \{0,1\} on scales decode\\
\quad needs reuse(scales) contract exact\\
when scales $\in$ \{1\} require precision $\in$ \{nf4,fp4\}
\end{tabular}
\end{minipage}
\caption{Frame-program syntax (a) and a SafeAuto declaration (b). Here $v$, $h$, $s$ and $f$ denote values, states, stages and factors.}
\label{fig:syntax}
\vspace{-3mm}
\end{figure*}

Figure~\ref{fig:syntax}(a) shows the syntax of our proposed frame-program language.
A program is a sequence of \emph{stages}. %
Stages pass \emph{values} to one another, such as \texttt{pixels} and \texttt{features}; each value has at most one producing stage. A stage declares what it reads, what it outputs and whether it runs on the CPU or the GPU.
Some data outlives the stage that writes it. We call such data a \emph{state}, such as a random generator, a KV cache or cross-frame memory. 
States make skipping a stage risky: a skipped stage can leave a state that a later stage reads.

Each value, state, and stage also lives in a \emph{scope}, which says how often it changes or runs. Scopes nest from the whole deployment through stream, frame, request and question down to a single token. %
In general, a stage recomputes the same result when its scope is narrower than the scopes of everything it reads; \S\ref{sec:rules} finds such stages. 
A value marked \texttt{snapshot} is built once and then only read. %

Removing or sharing a stage is safe only if nothing outside the program notices. A stage therefore lists its outside \emph{effects}, such as writing a file; marking the list \texttt{complete} asserts that it has no others. \texttt{observe} lists the values the outside world sees, such as predicted trajectory; these must match the original.

Finally, a \emph{factor} is one optimization choice a tool offers, such as the weight precision. It lists the options to choose from and the stages they change. It also states what must hold for the change to be legal. %
A \emph{constraint} rules out combinations of factors, such as scale reuse without 4-bit weights. 
As an example, Fig.~\ref{fig:syntax}(b) declares SafeAuto using this language.

\paragraph{Why declare, not trace?} A tracer such as TorchDynamo~\cite{ansel2024pytorch2} can indeed see the tensor graph of one call, but the rules need what outlives a call, such as random state and caches, and a guarantee that a stage has no unlisted effects. A trace cannot give such information. A declaration states these facts directly and can be checked against the code by differential execution. %

\subsection{Deriving decisions}
\label{sec:rules}

From a description, \od{} decides how often each stage must run: never, once per scope, only when an output is due, or on every frame.
One set of rules, shared by all programs, derives these decisions.
Figure~\ref{fig:rules} writes them as inference rules: when the premises above the line hold, the decision below it follows.

\subsubsection{Rules}

\begin{figure*}[t]
\centering\small
$\mathit{Pure}(s)\triangleq\mathit{complete}(s)\wedge\mathit{effects}(s)=\emptyset\wedge\mathit{writes}(s)=\emptyset
\qquad
\mathit{Fut}\triangleq\{\bar h \mid \mathit{readers}(h)\neq\emptyset,\ \mathit{scope}(h)\sqsupseteq\textsf{stream}\}$
\par\vspace{-2mm}
\begin{mathpar}
\inferrule*[right=S-In]{v\notin\mathrm{dom}(\mathit{prod}) \\ \mathit{scope}(v)\sqsupseteq\sigma}{\mathit{Stable}(v,\sigma)}
\and
\inferrule*[right=S-Snap]{\mathit{snapshot}(v) \\ \mathit{scope}(v)\sqsupseteq\sigma \\ \mathit{scope}(\mathit{prod}(v))\sqsupseteq\sigma}{\mathit{Stable}(v,\sigma)}
\and
\inferrule*[right=S-Pure]{\mathit{scope}(v)\sqsupseteq\sigma \\ \mathit{Pure}(p) \\ \forall x\in\mathit{reads}(p).\ \mathit{Stable}(x,\sigma)}{\mathit{Stable}(v,\sigma)}\ \ p=\mathit{prod}(v)
\\
\inferrule*[right=Keep]{\overline{\mathit{writes}(s)}\cap\mathit{Fut}\neq\emptyset}{\mathit{Keep}(s)}
\and
\inferrule*[right=Keep-Up]{\mathit{Keep}(s) \\ v\in\mathit{reads}(s)}{\mathit{Keep}(\mathit{prod}(v))}
\and
\inferrule*[right=Delete]{\mathit{Pure}(s) \\ \forall v\in\mathit{out}(s).\ \mathit{uses}(v)=\emptyset\wedge v\notin\mathit{Obs}}{\mathit{Delete}(s)}
\\
\inferrule*[right=Reuse]{\mathit{Pure}(s) \\ \sigma\sqsupset\mathit{scope}(s) \\ \forall x\in\mathit{reads}(s).\ \mathit{Stable}(x,\sigma)}{\mathit{Reuse}(s,\sigma)}
\and
\inferrule*[right=Block]{\neg\mathit{Pure}(s)}{\neg\mathit{Reuse}(s,\sigma)}
\and
\inferrule*[right=Opt]{\mathit{Pure}(s) \\ \neg\mathit{Keep}(s)}{\mathit{Optional}(s)}
\\
\inferrule*[right=Opt-Scratch]{\mathit{complete}(s) \\ \mathit{effects}(s)=\emptyset \\ \neg\mathit{Keep}(s) \\ \forall h\in\mathit{writes}(s).\ \bar h\notin\mathit{Fut}\wedge\mathit{reset}(\bar h)\wedge\mathit{scope}(\bar h)\sqsupseteq\mathit{scope}(s)}{\mathit{Optional}(s)}
\end{mathpar}
\vspace{-7mm}
\caption{Rules for deriving stage decisions. $\bar h$ resolves state aliases. $\mathit{prod}(v)$ and $\mathit{uses}(v)$ name a value's producer and consumers. $\mathit{Obs}$ contains the observed outputs. \textsc{Reuse} selects the outermost eligible scope.}
\label{fig:rules}
\vspace{-3mm}
\end{figure*}

The rules rest on three derived properties: purity, stability, and future-read states.
Firstly, a stage is \emph{pure} if it declares a complete, empty list of effects and writes no state.
Secondly, a value is \emph{stable} in scope $\sigma$ if nothing it depends on changes within $\sigma$: it is an input that lives at $\sigma$ or outside it (\textsc{S-In}), a snapshot built at $\sigma$ or outside it (\textsc{S-Snap}), or the output of a pure stage whose inputs are stable (\textsc{S-Pure}). States are never stable.
Thirdly, $\mathit{Fut}$ is the set of states that later frames read. We call the contents of the states in $\mathit{Fut}$ the program's \emph{history}, and write $H_t$ for those contents after frame $t$.
Based on these properties, the rules give each stage one of five decisions:
\begin{itemize}\setlength{\itemsep}{1pt}
\item \textbf{(1) Keep what the future reads:} A stage that writes a state later frames read must run on every frame (\textsc{Keep}), and so must every stage that feeds it (\textsc{Keep-Up}). 
\item \textbf{(2) Delete unused work:} A pure stage whose outputs nobody reads or observes can be removed (\textsc{Delete}). %
\item \textbf{(3) Reuse, or compute once:} A pure stage whose inputs are stable in an enclosing scope runs once per that scope (\textsc{Reuse}). Later calls read the same inputs and can return the cached result. Reuse at the deployment scope moves the work to initialization.%
\item \textbf{(4) Run only when needed:} A stage that is not kept may be skipped on frames whose output nobody needs (\textsc{Opt}), even if it writes state, as long as that state is scratch reset for every target (\textsc{Opt-Scratch}). 
\item \textbf{(5) Reject:} A stage that writes state or has effects gets no generic reuse (\textsc{Block}); the analyzer records the write and its source location for the Agent or the adapter.
\end{itemize}

As an example, in Fig.~\ref{fig:syntax}(b), SafeAuto's three questions read the same pixel snapshot and weights. The pure \texttt{vision} stage can therefore run once for the request (\textsc{Reuse}). But \texttt{prepare} writes the Python random state that the next request reads. \textsc{Keep} retains that stage, and \textsc{Block} rules out caching its result across requests.

\subsubsection{Guarantees}
\label{sec:guarantees}
Of the five decisions above, \emph{Run only when needed} is the risky one: it lets the runtime skip optional stages, and so generate a trajectory only on some frames. The skipped frames must still leave the history exactly as full processing would. Otherwise every later trajectory is computed from a wrong past, and the error shows up only frames later.

\begin{theorem}[History invariance]\label{thm:history}
Let $K$ be the stages with $\mathit{Keep}(s)$, let every other stage satisfy $\mathit{Optional}(s)$, and let no stage in $K$ read a state that a stage outside $K$ writes. For any input sequence and any set $\Gamma$ of frames on which the optional stages run, running the stages of $K$ on every frame in input order produces the same sequence of states in $\mathit{Fut}$ as running every stage on every frame, and the outputs at frames in $\Gamma$ are the same in both runs.
\end{theorem}

Informally, split the stages into those that keep the history and those that only produce a trajectory. If the first group runs on every frame and uses nothing the second group writes, the second group can run on any subset of frames without changing the history or the trajectories. 
For example, in Alpamayo, \texttt{prepare}, \texttt{vision}, \texttt{ingest} and \texttt{commit} keep the history, and \texttt{generate} only produces the trajectory. %
By Theorem~\ref{thm:history}, the runtime can run \texttt{generate} on every second frame and still get the full-history trajectory.
Appendix~\ref{app:proofs} gives the proof.

\subsection{Producing candidates}
\label{sec:candidates}
A \emph{candidate} is the original program with some rewrites applied.
\od{} produces candidates in two ways: tools apply reusable rewrites wherever the rules allow, and a coding Agent edits the program source.

A tool is written once and serves every program. The catalog covers various tools, including: computing invariant work once, slicing outputs, visual and prefix-KV reuse, template prefill, quantization, compilation, CUDA Graph capture, speculation, parallel preparation, and switching inference engines.
Tools that change arithmetic such as quantization may change outputs and must also meet the fidelity budget.

Some tasks are beyond the capabilities of the tools, and that's why coding agents are needed.
Agents can do program-specific source changes.
Moreover, it works at a finer grain than the tool rules.
If a stage mixes deterministic steps with a random one, the rules must treat the whole stage as random and refuse to cache it, while the Agent can cache the deterministic steps and reruns only the random one. 
The Agent only proposes rewrites; it cannot edit the evaluator, read unseen inputs, or approve its own candidate.

The two paths run separately, and the evaluator checks both. 
The search applies each combination of tool settings to the original program and hands the fastest ones to the qualifier (\S\ref{sec:search}).
The Agent improves program step by step: each faster edit that passes the checks becomes the base of its next edit. Guided by the stage profile, the Agent finds SafeAuto's cross-question prefix KV reuse on its own (1390\,ms per request, against 1795\,ms for the same Agent without the profile), the same reuse boundary as the hand-written tool.

\subsection{Checking candidates against the original}
\label{sec:check}

\begin{figure}[t]
\centering
\includegraphics[trim=0 4bp 0 0,clip,width=\columnwidth]{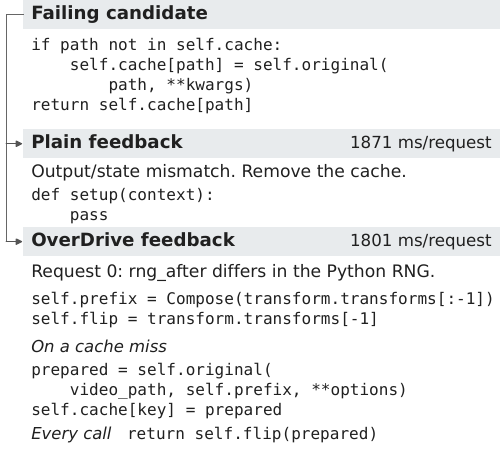}
\caption{Two Agent repairs for SafeAuto's processor cache.} %
\label{fig:agent-repair}
\vspace{-5mm}
\end{figure}

A description can omit a side effect, and an Agent's source edit lies outside what the rules see.
The evaluator in \od{} therefore runs every candidate next to the original program and compares the two runs.

In Fig.~\ref{fig:agent-repair}, we intentionally inject a cache step into the code of SafeAuto in its video preparation step. 
Since this step contains a random step, the cache changes the program's behavior. 
The evaluator runs this candidate and the original on the same requests and compares their outputs and state (or \emph{observables}) after each request.
In this case, their outputs match, but the state differs, so the candidate fails.
The evaluator then reports the \emph{first divergence}: the first request and the first value on which the two runs differ.
With this report, the Agent keeps the cache and moves only the random step out of it. Such change leads to a faster 1801\,ms implementation.
Without the first divergence report, the Agent only knows that the two runs mismatch, and might remove the entire cache mechanism, leading to a slower 1871\,ms implementation.

\section{Structure-Guided Search}
\label{sec:search}
\label{sec:measure}
The rules of Section~\ref{sec:design} specify which rewrites are legal, but not which configuration is fastest. The possible configurations are just too many to try. %
This section uses SafeAuto to show how \od{} searches candidates effectively.

\subsection{Branch Cutting}
\label{sec:search-discard}
Two steps shrink the space without running anything. 
\emph{Applicability} removes configurations a tool cannot build. For example, scale precomputation needs quantized weights, and two normalization installers exclude each other. This leaves 158,400 of SafeAuto's 304,128 base configurations. 
\emph{Equivalence} merges configurations that build the same program. For example, the number of full-precision layers is irrelevant without quantization, %
and a prefetch mode is irrelevant when prefetch is off. This leaves 63,840 distinct programs, 21\% of the base configurations. Both steps follow from the tool descriptions and cost no GPU time.

\subsection{Factor grouping}
\label{sec:search-parts}

\begin{figure}[t]
\centering
\includegraphics[trim=0 4bp 0 0,clip,width=\columnwidth]{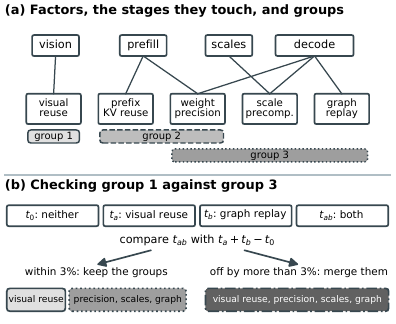}
\caption{Factor grouping (a) and the four-measurement test for merging groups (b).}
\label{fig:factor-groups}
\vspace{-5mm}
\end{figure}

If two optimization factors are independent, their effects on latency can be estimated separately and then summed to predict the combined effect, thus greatly reducing the number of measurements needed.
This leads to the idea of grouping. 

\od{} groups factors that touch a common stage (e.g. they all affect the prefill stage) or share a constraint (e.g. scale precomputation requires quantized weights). 
A factor can belong to several groups (Fig.~\ref{fig:factor-groups}(a)). 
Ideally, if each factor is an independent group, the search space can be very small.
Because factors in different groups change different stages, their effects on latency roughly add up. 
However, this sum is an approximation.
The search still verifies whether two groups' effects really add up.
Given two factors, each from a group, the search considers four measurements: neither changed ($t_0$), each changed alone ($t_a$, $t_b$) and both changed ($t_{ab}$).
If $t_{ab}$ differs from $t_a+t_b-t_0$ by more than a set threshold (3\% in this example), the two groups interact, and the search merges them  as a single group (Fig.~\ref{fig:factor-groups}(b)).

However, the factor of tuning each layer's precision can break the grouping strategy.
Think of a 32-layer transformer. Each layer's precision also changes its neighbors' latency. Each factor thus touches its neighbors' stages.
If we keep following the group-merge procedure described above, we will end up with all 32 factors into a single group with $m^{32}$ combinations, where $m$ is the number of settings per factor. 
To this end, \od{} searches this type of group with a separate layer-wise search. 
Specifically, it tries one layer at a time, varying its precision, and records each layer's effect. It then uses these records to predict the effect of changing several layers together and measures the predicted best. It reverts the responsible layers when the program output changes.

\subsection{Reusing measurements}
\label{sec:search-reuse}

Sometimes we need to re-search when the age budget changes. 
Age budget affects when frames queue and when trajectories become available.
In this case, \od{} can reuse many of its previous measurements to avoid starting from scratch.
Specifically, it uses the preparation, history-update, and trajectory times measured at the old period to simulate each plan at the new one.
\od{} first tests the plan predicted to give the highest coverage. It then uses the stage times observed in that run to update its predictions for the remaining plans and choose which to test next.
Thus a new age budget requires only re-scoring based on the guide of past measurements.

\subsection{Qualifying candidates}
\label{sec:search-qualify}

The search picks candidates on development inputs, so the picked candidate can still deviate on new inputs.
The qualifier therefore tests the search's fastest candidates on inputs the search never saw.
The evaluator checks each shortlisted candidate on new inputs, and the qualifier admits a candidate if it deviates from the original on at most a fraction $\alpha$ of them. It delivers the fastest admitted candidate.

For SafeAuto (\S\ref{sec:q4}), the fastest shortlisted program takes 1,136\,ms per request and deviates from the original on 2 of 107 unseen driving clips. The qualifier admits it at $\alpha=2.5\%$ and rejects it at $\alpha=1\%$.
Of course, running every shortlisted candidate on the whole population can cost too much. The evaluator runs each candidate on a sample drawn uniformly without replacement, and the qualifier admits a candidate only if an exact upper confidence bound on its deviation fraction, computed from the hypergeometric distribution and corrected for the number of shortlisted candidates, is within $\alpha$.

\section{Stream Runtime}
\label{sec:execution}

\begin{figure}[t]
\centering
\setlength{\abovecaptionskip}{3pt}
\includegraphics[width=\columnwidth]{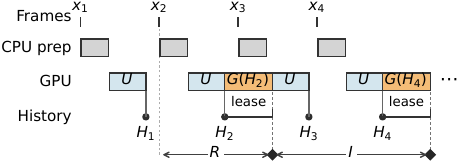}
\caption{{A stream that updates history ($U$) on every frame and generates a trajectory ($G$) on every second frame. Diamonds mark publication.}}
\label{fig:runtime-timeline}
\vspace{-2mm}
\end{figure}

Frames keep arriving while the program runs, and the runtime must serve them on time while keeping the model's history correct.
Given a qualified implementation found by the search, a \emph{planner} chooses a serving plan, given input period and age budget. The runtime executes a split that the rules of \S\ref{sec:rules} derive from the description: stages marked \textsc{Keep} run on every frame, and stages marked \textsc{Optional} run only when a trajectory is wanted. 
We denote by $U$ the history update and by $G$ the \textsc{Optional} stages. 
This section shows how the runtime schedules the two parts, following Fig.~\ref{fig:runtime-timeline}. %

\subsection{Frame history update}
\label{sec:rt-history}

For each frame $x_t$, the runtime executes the stages marked \textsc{Keep}, advancing the program's history from $H_{t-1}$ to $H_t=U(H_{t-1},x_t)$. Theorem~\ref{thm:history} guarantees that $H_t$ is the same whether or not the \textsc{Optional} stages run on this frame. We call a history $H_t$, tagged with the time of $x_t$, a \emph{version}; it tells the \textsc{Optional} stages which frame's history they read.
In Fig.~\ref{fig:runtime-timeline}, CPU workers prepare the camera inputs ahead of GPU, and each $U$ produces the next version.

\subsection{Trajectory publishing}
\label{sec:rt-output}

The update keeps every version of the history correct; publishing turns some of these versions into trajectories.
Once $H_t$ is ready, the plan decides whether this frame also runs $G$ to compute a trajectory $y_t=G(H_t,x_t,\xi_t)$, where $\xi_t$ is the randomness drawn for it (orange blocks in Fig.~\ref{fig:runtime-timeline}).
With the same history, input, arithmetic and random draws, $y_t$ equals the trajectory that full processing computes.

While $G$ reads $H_t$, it holds a lease on this version, and the next $U$ starts only after the lease is released.
The history can therefore be updated in place; Alpamayo's KV cache, for example, is never copied per frame.

The runtime publishes $y_t$ at time $p_j$ together with the version's source time $s_j$.
These two times give the age $R_j$ and the interval $I_j$ of \S\ref{sec:model}, and hence coverage (Equation~\ref{eq:coverage}).%

\subsection{Choosing the plan}
\label{sec:rt-plan}
A \emph{serving policy} decides which frames produce a trajectory. 
For example, the policy \emph{Every-$m$} produces a trajectory on every $m$-th input; here we call $m$ the \emph{cadence}.
\emph{Ingestion-first} policy produces one whenever no prepared frame is waiting.
Both keep every history update.
We also compare against \emph{latest-ready}, which processes only the newest prepared frame and drops older waiting ones (Fig.~\ref{fig:stream}); for a program with history, these drops leave gaps in it, so it serves only as a baseline.
A \emph{plan} fixes a policy and its parameter, such as every-$2$. 
Just as the search of \S\ref{sec:search} picks the fastest implementation among configurations, the planner picks the plan with the highest coverage among policies and their parameters.

A plan is feasible only if the inference keeps up with the inputs. 
Let $A$ be the inference time of one history update and $E$ the extra inference time of one trajectory.
Every $m$ inputs bring $mT$ of time and need $mA+E$ of inference work, so inference keeps up only if $A+E/m<T$; otherwise the backlog grows without bound~\cite{loynes1962stability}.
Producing fewer trajectories saves only $E$, never $A$.
If $A<T$, a large enough cadence always keeps up; the smallest is $m_{\min}=\lfloor E/(T-A)\rfloor+1$.
If $A\ge T$, the update alone exceeds the period: no policy keeps up, and only a faster implementation from \S\ref{sec:search} helps.

Next, among the plans that keep up, the planner chooses as follows.
It first discards plans that change the results: each plan's published trajectories and final history must match a replay of the same inputs.
Among the rest, it chooses the plan with the highest coverage at the requested age budget (Equation~\ref{eq:coverage}).
It measures each plan's coverage in two real-time replays and keeps the lower one, so that a plan near capacity that kept up by luck in one replay is not chosen.
If none keeps up, it reports the period and the saturated resource.

\section{Implementation}
\label{sec:implementation}

\od{} is a Python layer that drives inference engines such as vLLM, as well as programs implemented directly in PyTorch.\footnote{We used AI coding agents (Claude Code and Codex) to write parts of \od{}'s code and to run experiments; the authors designed the system and checked every reported result against its raw measurements.} 
Figure~\ref{fig:od-backend} shows how it deploys Impromptu on vLLM with two commands and one backend.

\texttt{optimize} is the offline stage. It reads the program, which consists of its description and the entry code of its released deployment (\texttt{impromptu.py}). The user also names the backend and supplies development inputs, unseen inputs, the input period $T$, the age budget $B$ and the fidelity budget $\alpha$. 
The output is a \emph{delivery}, a JSON file (\texttt{impromptu.delivery.json}) that \texttt{serve} reads. 
The file includes the implementation $\theta$, the serving plan and the identity under which both were measured.

The backend is written once per engine (lines 1--6). Its \emph{tools} take a setting of $\theta$ and return the engine argument or request rewrite that realizes it. 
Its \emph{operations} are the calls the backend accepts from \od{}'s runtime. For example, vLLM and SGLang offer \texttt{run}. For programs with persistent history, a backend can also expose \texttt{ingest} and \texttt{generate}, so a frame can update history without computing a trajectory.

\texttt{serve} is the online stage. Its inputs are the JSON delivery file and camera stream; its outputs are the published trajectories. It starts the backend with $\theta$ and runs the plan in \od{}'s own process (lines 8--14). The plan takes frames from the queue. 
On a backend that offers \texttt{ingest}, after each ingest, it decides whether to also compute a trajectory.%

\begin{figure}[t]
\begin{lstlisting}[style=sh]
$ overdrive optimize impromptu.py --backend vllm \
    --dev dev/ --unseen unseen/ --period 500 \
    --age-budget 1000 --alpha 0.025
$ overdrive serve impromptu.delivery.json --stream cam0
\end{lstlisting}
\begin{lstlisting}[style=py]
class VLLM(od.Backend):   # request-level
    ops = {'run'}
    settings = {'precision': ('bf16', 'fp8'),
                'template': (0, 1), 'spec': (0, 4, 16)}
    def engine_args(self, program, theta): ...
    def rewrite(self, request, program, theta): ...

for frame in plan.take(queue):  # serve
    if 'ingest' in backend.ops:
        lease = executor.ingest(frame)
        y = executor.release(lease,
            generate=plan.wants(frame, queue))
    else:
        y = backend.run(program.request(frame))
\end{lstlisting}
\caption{Deploying Impromptu on vLLM with \od{}.}
\label{fig:od-backend}
\vspace{-2mm}
\end{figure}

\od{}'s core takes 1,894 lines of Python, and the glue code size is small.
A backend is written once per engine (60--216 lines), and the entry code that reads a program's inputs and parses its outputs, is once per program (39--235 lines). %

\section{Evaluation}
\label{sec:eval}
In the evaluation section, we aim to answer five questions:
\textbf{Q1:} Can \od{} beat expert implementations and inference engines? (\S\ref{sec:q1})
\textbf{Q2:} Does one set of rules generalize across programs? (\S\ref{sec:q2})
\textbf{Q3:} Does \od{} keep trajectories fresh under load without changing them? (\S\ref{sec:stream-evaluation})
\textbf{Q4:} Does \od{} find faster programs with less search? (\S\ref{sec:q4})
\textbf{Q5:} What overhead does \od{} add? (\S\ref{sec:q5})

\textbf{Baselines and comparisons.}
For \textbf{single-frame latency} (Q1), we compare with the original programs as released by their authors, FlashDrive's expert implementation of Alpamayo~\cite{li2026flashdrive}, and vLLM and TensorRT-LLM on Impromptu.
To test the \textbf{program rules} (Q2), we vary one declared fact at a time and examine the resulting decisions.
For \textbf{serving} (Q3), we compare the selected plan with two serve plans: processing every frame, and dropping stale frames.
For \textbf{search} (Q4), we use greedy search, random search, SMAC3~\cite{lindauer2022smac3} and \od{}, starting from the original SafeAuto program and its full configuration space.

\textbf{Workloads and data.} All 5 programs run on a RTX 4090. 
SimLingo uses CARLA routes and MindDrive uses Bench2Drive dataset on CARLA~\cite{dosovitskiy2017carla}.
Impromptu  uses nuScenes front-camera images, SafeAuto uses BDD-X videos, and Alpamayo uses NVIDIA PhysicalAI-Autonomous-Vehicles clips. 
Each program's inputs are split in two: the search sees only a development set, and the qualifier checks the frozen shortlist on a held-out set the search never saw.

\textbf{Metrics.} Single-frame latency is the time to process one frame end-to-end. 
Stream time per frame is the time to serve a whole camera stream divided by its number of input frames.
Age-budget coverage is the fraction of time the vehicle's latest trajectory meets its age budget. Q5 measures offline optimization time and the per-frame dispatch overhead added to the same implementation running serially.

\subsection{Q1: Can \od{} beat expert implementations and inference engines?}
\label{sec:q1}

\begin{figure}[t]
\centering
\includegraphics[trim=0 10bp 0 0,clip,width=\columnwidth]{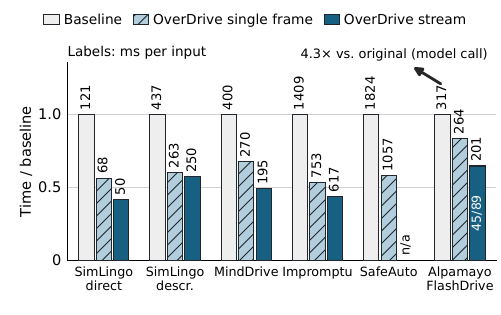}
\caption{\od{} improves every original program on a single frame, including FlashDrive's expert implementation, which is itself 4.3$\times$ faster than the original Alpamayo. On a live camera stream, \od{} serves each frame even faster.}
\label{fig:q1-delivery}
\vspace{-3mm}
\end{figure}

We time each program in two settings. In the single-frame setting, one input is inferred at a time. In the stream setting, inputs arrive continuously, and we report the average elapsed time per input. SimLingo runs in two modes: \texttt{direct}, which outputs waypoints, and \texttt{description}, which first writes a scene description before waypoints.

Across the four original programs, \od{} cuts single-frame time by 1.5--1.9$\times$ (Fig.~\ref{fig:q1-delivery}). On Alpamayo, it is 1.20$\times$ faster than FlashDrive, an expert implementation that is itself 4.3$\times$ faster than the original Alpamayo. On streams, \od{} serves each frame 1.6--2.4$\times$ faster than the baseline. SafeAuto answers three questions about a recorded clip per request and has no frame stream, so we time it only per request. \S\ref{sec:q2} breaks down where each major gain comes from.

\begin{table}[t]
\centering\small
\setlength{\tabcolsep}{3.5pt}
\begin{tabular}{@{}lrrr@{}}
\toprule
Baseline & Engine & \od{} & Speedup\\
\midrule
vLLM (tuned n-gram) & 849\,ms & 499\,ms & 1.70$\times$\\
TensorRT-LLM & 1,268\,ms & 521\,ms & 2.44$\times$\\
\bottomrule
\end{tabular}
\caption{Paired latency from a prepared input to the parsed trajectory on 171 Impromptu images. TensorRT-LLM 1.2.1 uses its official multimodal PyTorch backend.}
\label{tab:q1-engines}
\vspace{-3mm}
\end{table}

Impromptu's released deployment already runs on vLLM, so we also compare \od{} with two tuned engines on it: 
vLLM with tuned n-gram speculation, and TensorRT-LLM through NVIDIA's official multimodal path with its defaults. All deployments load the same weights and process 171 images from five scenes one at a time. 
The same \od{} configuration is 1.70$\times$ as fast as tuned vLLM and 2.44$\times$ as fast as TensorRT-LLM (Table~\ref{tab:q1-engines}). Impromptu declares that every trajectory response starts with the same 63 tokens, a program fact no engine sees. \od{} moves this prefix into prefill and decodes the remainder with FP8 and n-gram speculation. \od{} was faster than TensorRT-LLM on every image in both runs. 
For both deployments, every trajectory stayed within 0.5\,m of the original model's on all 171 images.

\subsection{Q2: Does one set of rules generalize across programs?} 
\label{sec:q2}

\textbf{Rules follow facts.} To test whether the rewrites the analyzer allows really come from the description (instead of analyzing source code or hardcoding rewrite instructions), we change one declared fact at a time and rerun the analyzer. Each change removes exactly the rewrite whose premise it breaks (Table~\ref{tab:perturb}). For example, once Alpamayo's history commit reads \texttt{generate}'s scratch, the analyzer no longer lets a frame skip \texttt{generate}, because the premise of Theorem~\ref{thm:history} no longer holds. A malformed description, such as a scope cycle or an alias cycle, is also rejected before analysis.

\begin{table}[t]
\centering\small
\begin{tabular}{@{}>{\raggedright\arraybackslash}p{4.2cm}>{\raggedright\arraybackslash}p{3.4cm}@{}}
\toprule
Changed declared fact & Rewrite lost\\
\midrule
SafeAuto \texttt{pixels} scoped per question & reuse of \texttt{vision} across questions\\
SafeAuto \texttt{vision} effects incomplete & reuse of \texttt{vision}; set $<40$\\
SafeAuto \texttt{quant\_metadata} varies per token & computing scales once\\
SafeAuto prefix matched by text & guarded prefix KV reuse\\
SimLingo full logits observed & deleting the unused head\\
Alpamayo \texttt{generate} writes an alias of the history & \texttt{generate} optional (now kept)\\
Alpamayo sampling RNG not reset per target & \texttt{generate} optional\\
Alpamayo \texttt{commit} reads \texttt{generate} scratch & \texttt{generate} optional\\
Scope or alias cycle & description rejected\\
\bottomrule
\end{tabular}
\caption{Rewrites lost after changing one fact at a time.}
\label{tab:perturb}
\vspace{-3mm}
\end{table}

\begin{figure}[t]
\centering
\setlength{\abovecaptionskip}{3pt}
\includegraphics[width=\columnwidth]{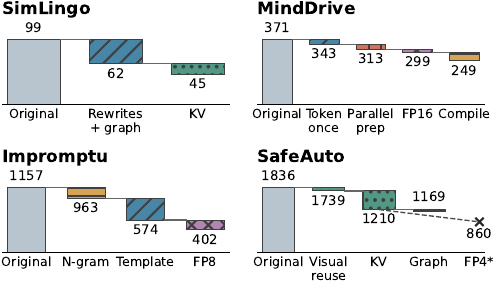}
\caption{Incremental savings by program. Labels give remaining latency (ms). SafeAuto's FP4 branch (*) ran fastest but deviated too often from the original answers.}%
\label{fig:scope-paths}
\vspace{-3mm}
\end{figure}

\textbf{Each program gains in a different place.} The same rules reach different decisions for each program: the history rules apply only to MindDrive and Alpamayo, which carry model memory across frames, while SafeAuto carries its preprocessing random state across requests. The gains differ accordingly (Fig.~\ref{fig:scope-paths}). MindDrive gains from computing token setup once and preparing cameras in parallel, then from precision and compilation. Impromptu's largest step comes from its output format, as the template removes decoded tokens. SafeAuto's comes from reusing visual features and the common prefix KV within a request. One rule can also serve several programs: \textsc{Delete} removes scores at unused token positions in SimLingo and preprocessing of the images Alpamayo never passes to its model.

\textbf{Descriptions are small.} The five descriptions have four to seven stages, at most ten values and 149--345 lines of JSON. 
The same analyzer uses them to identify which stages can be reused or skipped and which must run on every frame.

\subsection{Q3: Does \od{} keep trajectories fresh under load without changing them?}
\label{sec:stream-evaluation}

\begin{figure}[t]
\centering
\includegraphics[width=\columnwidth]{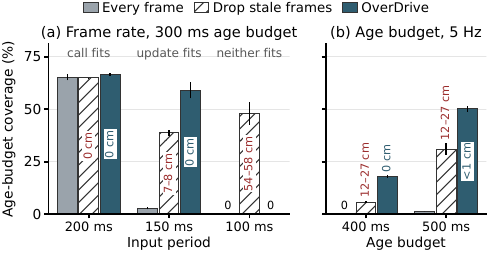}
\caption{Across frame rates (a) and age budgets (b), \od{} achieves the highest age-budget coverage without changing any trajectory; baseline methods either is low in coverage or changes trajectories significantly.}
\label{fig:q3-service}
\vspace{-3mm}
\end{figure}

Under load, \od{} raises coverage by 11--24 percentage points over dropping stale frames; every trajectory it publishes matches full-history processing (Fig.~\ref{fig:q3-service}). For each frame rate and age budget, \od{} selects the plan with the highest coverage among those that preserve frame history (\S\ref{sec:rt-plan}).

\textbf{Changing the frame rate.} We serve MindDrive at a 300\,ms age budget (Fig.~\ref{fig:q3-service}(a)). The original program never meets it. \od{}'s implementation cuts a full call to 167\,ms and a history update to 110\,ms, so at 200\,ms processing every frame reaches 64--67\% of coverage. 
At 150\,ms, a full call no longer fits in the period, but the history update still does: processing every frame leads to coverage of only 2--3\%, and dropping stale frames reaches 37--40\% but changes the trajectories. \od{} updates history on every frame and generates when it catches up, reaching 55--63\% with trajectories, and leaves memory unchanged. At 100\,ms, even the update exceeds the period, and no history-preserving plan keeps up.

\textbf{Changing the age budget.} We serve Alpamayo at 5\,Hz, where processing every frame meets either budget at most 1\% of the time (Fig.~\ref{fig:q3-service}(b)). 
The best plan changes with the budget. At 400\,ms it generates on every second frame, 11-13 points above frame dropping, and reproduces all 90 full-history trajectories. At 500\,ms it switches to \texttt{ingestion-first}, 15-24 points above frame dropping, with trajectory change within 2.03\,cm. 
\od{}'s planner indeed picks these plans, confirming the effectiveness of its selection strategy.

\subsection{Q4: Does \od{} find faster programs with less search?}
\label{sec:q4}
Take SafeAuto as an example. Under the same query cap, \od{} finds programs 29--38\% faster than the best baseline in all three runs (Table~\ref{tab:search-runs}).
SafeAuto declares $5.69\times10^{18}$ configurations. 
Each method starts from the original program and may use at most 200 queries and 14 hours, measuring every candidate on the same 32 development inputs.
Greedy, SMAC and random search explore the full declaration without \od{}'s rules or profiles.
Failed queries count against each method's cap, and so does \od{}'s profiling.

\begin{table}[t]
\centering\small
\begin{tabular}{lrrr}
\toprule
SafeAuto run & \od{} & Greedy & SMAC\\
\midrule
Initial & 1074 & 1740 & 1657\\
Cold start 1 & 1057 & 1696 & 1700\\
Cold start 2 & 1136 & --- & 1604\\
\bottomrule
\end{tabular}
\caption{Request latency (ms) of each method's final program after 200 queries, median of three independent timing blocks. Greedy stopped after 152 queries in cold start 2.}
\label{tab:search-runs}
\vspace{-3mm}
\end{table}

\begin{figure}[t]
\centering
\setlength{\abovecaptionskip}{3pt}
\includegraphics[width=\columnwidth]{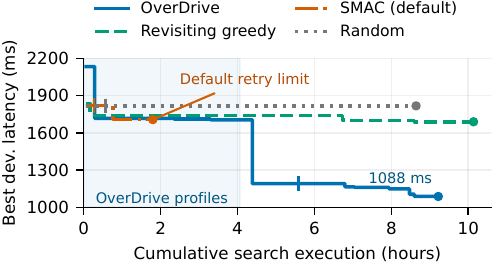}
\caption{\od{} finds a 1088\,ms SafeAuto program in 9.2 hours, counting its profiling (shaded); no baseline finds programs better than 1690\,ms.}
\label{fig:full-space-search}
\end{figure}

\textbf{Where the lead comes from.} \od{} first spends 4.1 hours changing one layer at a time and recording which inputs each change affects (Fig.~\ref{fig:full-space-search}). 
Right after profiling, its first joint proposal already drops to 1192\,ms, below anything the baselines find in their entire search.
By 9.2 hours, \od{}'s best candidate reaches 1088\,ms, while greedy search's best after 10.1 hours is 1690\,ms. 
SMAC stops after 49 queries at about 2 hours by default, when its selector can no longer propose an untried configuration.%

\textbf{The speedup persists on unseen inputs.} On 107 inputs the search never saw, \od{}'s programs stay within the user's fidelity budget: at 2.5\% and 5\%, the qualifier delivers 1136 and 1057\,ms, against SMAC's 1604\,ms.

\begin{figure}[t]
\centering
\setlength{\abovecaptionskip}{3pt}
\includegraphics[width=\linewidth]{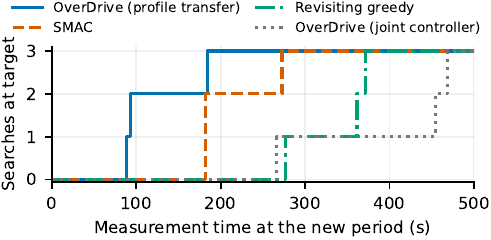}
\caption{Time to the first working plan at the new frame rate, including failed queries.}
\label{fig:first-delivery}
\vspace{-3mm}
\end{figure}

\textbf{Reusing measurements.} 
When the frame rate changes, the serving plan must be chosen again. We test this on Alpamayo, and change its camera stream from one frame every 200\,ms to 300\,ms. Each method searches three times, and every measurement at the new rate counts, including failed queries (Fig.~\ref{fig:first-delivery}). 
\od{} reuses measurements from the old rate to predict which plan works best at the new one; the baselines instead restart their search from the best old plan. 
\od{} finds a working plan after a median of 93\,s of measurement, against 182\,s for SMAC and 361\,s for greedy.

\subsection{Q5: What overhead does \od{} add?}
\label{sec:q5}

\begin{figure}[t]
\centering
\setlength{\abovecaptionskip}{3pt}
\includegraphics[width=\columnwidth]{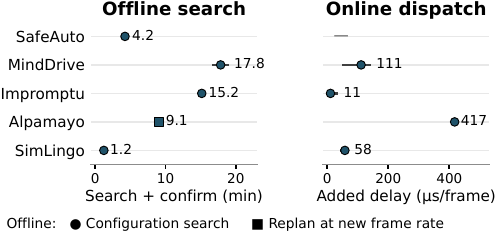}
\caption{Offline search time on small configuration sets, and the delay \od{}'s scheduling adds per frame before the model call. Points show medians and lines span the observed range. A dash (---) indicates no separate timing.}
\label{fig:q5-cost}
\vspace{-3mm}
\end{figure}

\textbf{Offline search.} Each query builds, warms up and checks one candidate, however large the space; a larger space needs more queries. 
We time each search from its first query to the end of its confirmation run, including startup, warm-up and failed queries, and run every search at least twice.
On small sets of candidates, \od{} optimizes each of the five programs in under 19 minutes, including a final confirmation run (Fig.~\ref{fig:q5-cost}). 
As shown in \S\ref{sec:q4}, searching SafeAuto's full space of $5.69\times10^{18}$ configurations takes 9.2 hours. 

\textbf{Online dispatch.} 
At runtime, \od{} schedules frame processing to keep the vehicle's latest trajectory fresh.
To measure what this scheduling costs, we run the same implementation on the same stream twice, once serially and once under \od{}'s runtime, and compare how long each model call waits after its input is ready and the worker is free.
\od{} adds 11--417\,$\mu$s per frame, a negligible fraction of the frame period in every stream.
We omit SafeAuto because it takes video clips rather than live frames.

\section{Related Work}

\textbf{Inference engines and program-level serving.} Language-model serving has developed two kinds of optimizations. The first makes each model call faster: managing and compressing the KV cache~\cite{zhang2025jenga}, %
decoding several tokens per step by speculation~\cite{li2026adaserve}, quantizing weights~\cite{park2025decdec}, %
optimizing kernels with compilers~\cite{park2026trinity} %
and persistent kernels~\cite{cheng2026mpk,tileai2026tilert}, 
and co-designing models with edge hardware~\cite{tian2025clone}. 
The second exploits concurrent requests in large-scale serving: batching~\cite{yu2022orca}, separating prefill and decode~\cite{lin2026bullet},%
scheduling against per-request SLOs~\cite{goel2026qoserve}, scaling instances under bursts~\cite{xiang2025aegaeon}, and reusing work across requests~\cite{yu2025iccache}. 
Engines such as vLLM~\cite{kwon2023vllm}, SGLang~\cite{zheng2024sglang} and TensorRT-LLM~\cite{nvidia2024tensorrtllm} combine both. 
A camera stream served at batch size one gives the second kind little to act on. The first kind applies, and \od{} uses it as tools, deciding which combination fits each program and checking the result against the original. 

Some systems serve applications that call a language model several times, such as agents and retrieval pipelines. 
Instead of treating each call as an independent request, 
they track which calls belong to one application and how the calls depend on each other. 
Parrot schedules a call together with the calls that consume its output~\cite{lin2024parrot}, Teola overlaps the steps of an application's pipeline, such as retrieval and generation~\cite{tan2025teola}.
\od{} 
likewise optimizes the whole program but also tracks state across frames.

\textbf{Systems support for autonomous driving.} Work on making driving software respond in time takes two routes. One speeds up a model itself. FlashDrive hand-optimizes one driving model, Nvidia Alpamayo, using various techniques~\cite{li2026flashdrive}. 
FastV drops image tokens that later layers barely use~\cite{chen2024fastv}. 
\od{} starts from such implementations and applies rules that hold across driving programs; changes such as FastV's could serve as its tools. 
The other route meets timing requirements at run time. D3 trades off accuracy and latency: each module of a driving stack (e.g. detection, tracking and prediction) is assigned a deadline based on the current scene, and each module picks the most accurate computation that meets it~\cite{gog2022d3}. 
Prophet makes the timing of a perception pipeline predictable~\cite{liu2022prophet}. 
These systems schedule separate modules or models. \od{} works inside one end-to-end model: it decides which of the model's stages each frame must run and keeps the answers unchanged.

\textbf{Continuous context and video analytics.} 
A driving program consumes a continuous camera stream.
Streaming video models face the problem of a context that keeps growing while questions arrive.
ReKV stores the KV cache of past frames and retrieves the relevant part for each question~\cite{di2025rekv}. 
CrossInfer keeps one continuously updated multi-modal context, branches each answer from it, and runs the answer on whichever engine of an edge SoC should finish first~\cite{li2026crossinfer}. 
\od{} shares this separation of updating context from answering. 
Video analytics systems keep up with live video by lowering quality or dropping frames, accepting less accurate results. Chameleon adapts resolution and frame rate to the content~\cite{jiang2018chameleon}, and Reducto filters out frames whose results would not change~\cite{li2020reducto}. A driving model with history cannot drop a frame without changing later answers, so \od{} computes fewer trajectories but keeps every history update.

\textbf{Search and AI-generated optimization.} 
General-purpose tuners treat a program as a black box over knobs: SMAC fits a model to past measurements to propose the next configuration, with conditions and forbidden combinations declared by the user~\cite{lindauer2022smac3}.
\od{} searches the same kind of space, but uses the program's description to boost search efficiency.
LLM-based optimization generates code and refines it by measurement: ADRS evolves systems algorithms this way~\cite{cheng2025adrs}, and KernelBench measures how well models write GPU kernels~\cite{ouyang2025kernelbench}. \od{}'s Agent applies this loop to a whole driving program's source.%

\section{Conclusion}
Driving programs built on VLMs must keep pace with a continuous camera stream, and optimizations written for one program rarely carry over to another. \od{} describes each program in one language and derives from the description which work can be reused or removed, which changes to search, and which state updates every frame must still perform. Offline, it delivers the fastest implementation that meets the fidelity budget; online, it defers trajectory generation when the program falls behind, without changing its history.
\od{} cuts single-frame time by 1.5--1.9$\times$ on four driving programs, and is a further 1.20$\times$ faster than an expert implementation. %
Its search finds an implementation 1.41$\times$ faster than the best found by SMAC, a standard autotuner. When a model cannot keep up with its camera, \od{} raises the fraction of time the vehicle holds a fresh trajectory from at most 3\% to 49--63\%, with trajectories nearly identical to full processing.

\clearpage
\bibliographystyle{plain}
\bibliography{paper}
\clearpage
\input{appendix-proofs}
\end{document}

%% file: appendix-proofs.tex
\appendix
\section{Why the stage rewrites preserve the program}\label{app:proofs}
\paragraph{Model.}
A frame supplies the same ordered input to the original and the transformed program. A stage reads input values, intermediate values and named state, then produces values, writes state and may perform outside effects. A state may persist across frames. The set $\mathit{Fut}$ contains the canonical states that a later frame reads. A program's history after a frame is the contents of these states. Two names for the same storage denote one state. Scopes have distinct instances: two requests create two instances even when they happen to have identical inputs.

The adapter description is \emph{faithful} when it accounts for the dependencies, mutable aliases, external effects and reset behavior used by the rules. A stage is pure when it writes no state and its complete list of external effects is empty. The proof fixes the build and numerical execution: equal declared inputs and state give equal results. This includes random generators, positions, cache cursors and metadata whenever they influence a later read. An independently reset per-target generator starts from the same state on a given target in both executions.

\paragraph{History invariance (Theorem~\ref{thm:history}).}
Let $K$ be the stages marked \textsc{Keep}. Every stage outside $K$ must satisfy \textsc{Optional}, and no stage in $K$ may read a state that a stage outside $K$ writes. For any input sequence and any set $\Gamma$ of selected frames, executing $K$ in input order on every frame, and the optional work on frames in $\Gamma$, gives the same history after every frame as full processing. The observed outputs on every frame in $\Gamma$ are equal.
\paragraph{Proof.}
Compare two runs that start from the same state, one full and one split. The rules ensure three facts. First, every stage writing $\mathit{Fut}$ is kept. Second, \textsc{Keep-Up} retains the producers of the values that kept stages read. Third, optional stages are pure or confine their writes to scratch and generators reset for each target, with no outside effects. The conflict premise applies after resolving aliases.

Induct on the frames. At entry to the first frame both runs agree on $\mathit{Fut}$ and on every state read by a kept stage. Suppose this holds on entry to frame $t$. Traverse the kept stages in their original dependency order. Each reads the same frame inputs and the same intermediate values, since their producers are kept and have already run. Each reads the same state: the entry values agree, prior kept writes agree, and optional work cannot write a state that it reads. Thus the stage produces the same values and performs the same writes in both runs. Every writer of $\mathit{Fut}$ was in this traversal. History therefore agrees after the frame, as do the states that kept stages will read next. This proves the induction step even when all optional work is skipped.

On a frame $t\in\Gamma$, traverse all stages in the original order. Optional computations read the same frame inputs, kept-stage results and live history. Scratch starts from the common target reset; earlier optional writes on this target agree by induction in stage order. Hence each observed output agrees. Skipping optional work on an earlier frame cannot affect this argument. $\square$
\paragraph{Example.}
An update that encodes a camera frame, appends its features to KV memory and advances the valid length must execute even on a frame with no published trajectory. A temporary generator reset for each selected target can belong to optional work. A shared generator whose state the next update reads cannot. The theorem concerns values on corresponding frames; the timestamps at which a result becomes available are measured in Q3.

\paragraph{Lemma (Stability within a scope).}
If $\mathit{Stable}(v,\sigma)$ is derived, $v$ is constant throughout each instance of $\sigma$.
\paragraph{Proof.}
Induct on the derivation. An input bound in an enclosing scope keeps its value for the instance. A snapshot constructed once in an enclosing scope is read-only thereafter, even if its producer used randomness when constructing it. For the remaining rule, a pure producer reads only values already proven stable. Re-executing it returns the same value. Mutable state cannot independently satisfy a stability premise. $\square$

\begin{theorem}[Reuse]\label{thm:reuse}
If $\mathit{Reuse}(s,\sigma)$ is derived, returning the outputs of the first call of $s$ for later calls within the same instance of $\sigma$ preserves all observable outputs and state.
\end{theorem}
\paragraph{Proof.}
The rule requires a pure stage with every read stable in $\sigma$. The lemma gives identical operands, hence identical outputs. Skipping a repeated call removes no write or outside effect. Every consumer therefore receives exactly what the original call supplied. Invalidate the stored value at the scope boundary or on a change of build. $\square$
\begin{theorem}[Delete]\label{thm:delete}
If $\mathit{Delete}(s)$ is derived, removing $s$ preserves every observed output and state.
\end{theorem}
\paragraph{Proof.}
The rule requires purity, no observed output of $s$, and no live consumer of any output of $s$. Removing the stage therefore changes neither state nor the inputs of any remaining stage. Induction over the remaining stages gives the same observations. $\square$
\paragraph{Numerical candidates.}
Changing layer precision or arithmetic creates a new candidate whose behavior must be measured. For a fixed finite population of $N$ inputs, a full census gives its exact deviation fraction. For a uniform sample of $n$ inputs without replacement, the number of events has a hypergeometric distribution conditional on the unknown total event count. Invert its lower tail for a one-sided upper confidence limit on that total. For $k$ frozen candidates use failure probability $\delta/k$ per candidate. By the union bound all $k$ upper limits hold together with probability at least $1-\delta$, so selecting the fastest admitted candidate retains the bound. The population, event definition and shortlist must be fixed before inspecting these data. The 107-clip census in Q4 uses the first, exact procedure.